\documentclass[10pt,twocolumn,letterpaper]{article}
\usepackage[pagenumbers]{cvpr}

\usepackage{graphicx}
\usepackage{float}
\usepackage{amsmath,amssymb}
\usepackage{booktabs}
\usepackage{multirow}
\usepackage{xcolor}
\usepackage{algorithm}
\usepackage{algpseudocode}
\usepackage{xspace}

\usepackage{color}
\usepackage{siunitx} 

\iffalse

\newcommand{\HL}[1]{\textcolor{blue}{#1}}
\newcommand{\MOD}[1]{\textcolor{green}{#1}}

\newcommand{\todop}[1]{\textcolor{red}{\emph{\bf \{#1\} }}}
\newcommand{\comment}[1]{}
\else

\newcommand{\HL}[1]{{#1}}
\newcommand{\MOD}[1]{{#1}}

\newcommand{\todop}[1]{\textcolor{blue}{\emph{\bf \{#1\} }}}
\newcommand{\comment}[1]{\todop{See comment}}
\fi

\definecolor{cvprblue}{rgb}{0.21,0.49,0.74}
\usepackage[pagebackref,breaklinks,colorlinks,allcolors=cvprblue]{hyperref}
\usepackage{etoolbox}

\makeatletter
\renewcommand{\paragraph}{%
  \@startsection{paragraph}{4}{\z@}%
    {8pt}%
    {-1em}%
    {\normalfont\normalsize\bfseries}%
}
\makeatother

\def\confName{CVPR}
\def\confYear{2027}

\newcommand{\method}{MVC-EM\xspace}
\newcommand{\vect}[1]{\boldsymbol{#1}}
\newcommand{\set}[1]{\mathcal{#1}}

\title{MVC-EM: Adapting Semantic Segmentation for Multi-View Consistency via LiDAR Geometry and Cross-View Self-Training}

\author{
  Zhijin Cao, Wenrui Ding, Zifei Zhang, Linman Wang, Guoyuan Li, Jiarong Lin\\
  Beihang University
}

\makeatletter

\def\@maketitle{%
  \newpage\null\vskip .375in
  \begin{center}
    {\Large\bfseries \@title\par}
    \vspace*{24pt}
    {\large \@author\par}
    \vspace*{6pt}
    \includegraphics[width=0.99\textwidth]{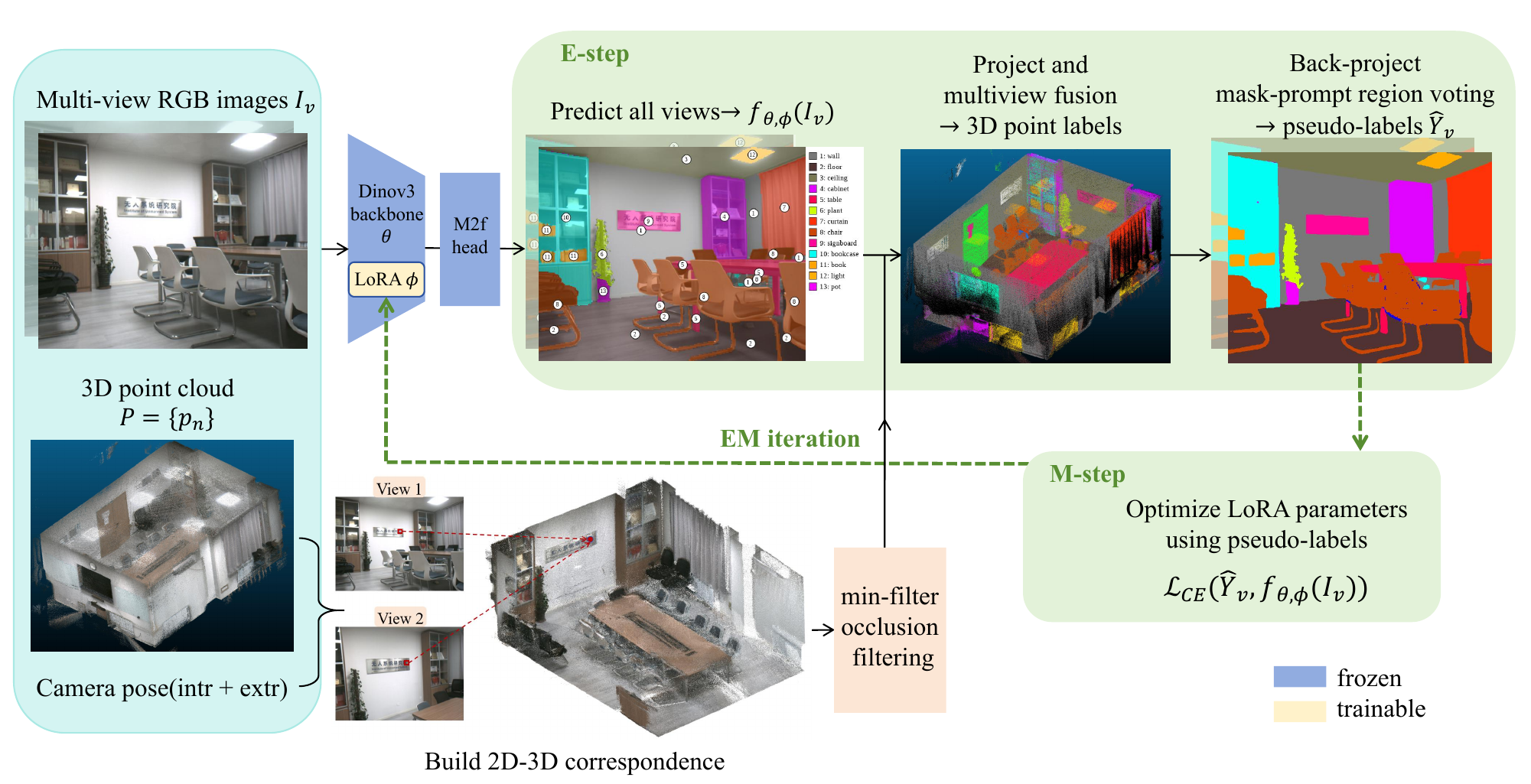}\par
    \captionof{figure}{Overview of \method. The E-step uses scene geometry to fuse multi-view semantic predictions and reprojects the consensus into pseudo-labels. The M-step adapts backbone LoRA parameters to these targets with pixel-wise cross-entropy, keeping the original backbone weights and segmentation head fixed. The two steps alternate to refine labels and representations.}\label{fig:overview}
    \vspace{6pt}
  \end{center}
}
\makeatother

\begin{document}
\maketitle

\iftrue 
\begin{abstract}

Vision foundation models such as the DINO series are primarily trained on large-scale 2D image datasets (e.g., ImageNet-1K, LVD-142M).
Their feature representations lack explicit 3D geometric constraints, which hinders consistent semantic predictions of the same physical object across viewpoints and limits their applicability to 3D scene perception.
To address this limitation, we propose MVC-EM, a self-supervised adaptation framework based on vision--LiDAR fusion.
The proposed method formulates multi-view scene adaptation as an Expectation--Maximization (EM) process. 
By jointly updating 3D semantic votes and 2D pseudo-labels, it alternately optimizes scene semantic estimates and model parameters to improve the consistency and accuracy of cross-view segmentation in the absence of manual annotations.
Experiments on ScanNet show that MVC-EM reduces the mean cross-view projection errors by \(11.1\%\), and improves the 2D semantic segmentation mIoU from \(61.9\%\) to \(64.3\%\). 
Qualitative results on real-world data captured with FAST-LIVO further demonstrate enhanced consistency of semantic predictions for the same physical object across different viewpoints.

\end{abstract}
\section{Introduction}
\label{sec:intro}

Semantic segmentation assigns semantic labels to individual pixels, serving as a foundational building block for understanding the objects and surfaces \MOD{within a 3D environment}~\cite{7478072}.
Leveraging 2D object recognition and image segmentation for 3D scene understanding constitutes a standard paradigm for 3D perception \MOD{in robotics and embodied vision}~\cite{jatavallabhula2023conceptfusion,li2025openmap,7989538,Yao2018MVSNetDI}.
Vision foundation models exemplified by the DINO series~\cite{caron2021dino,oquab2024dinov2,simeoni2025dinov3} have demonstrated \MOD{strong generalization} across tasks including image classification, object detection, and semantic segmentation.
However, these models are predominantly trained on large-scale 2D image datasets and \MOD{thus lack explicit 3D geometric inductive biases}~\cite{freda2024probing,you2025multiview}.

Given multi-view images captured from the same scene, viewpoint changes, occlusions, and inter-image variations in visual appearance can \MOD{produce inconsistent semantic predictions for the same physical object}; furthermore, the lighting and appearance of real-world scenes often deviate from the pretraining distribution, necessitating \MOD{scene-specific model adaptation} for reliable segmentation outputs~\cite{Ganin2015DomainAdversarialTO}.
\MOD{These two challenges, namely cross-view semantic inconsistency and distribution shift, jointly} hinder the deployment of vision foundation models in scenarios such as autonomous driving and robotic perception.

To address this limitation, most prior methods, e.g., PanopticNeRF-360~\cite{fuxiaoPanopticNeRF}, FiT3D~\cite{yue2024fit3d}, \MOD{rely on human annotations or dedicated 3D-annotated datasets to form geometric supervision}, incurring substantial annotation costs.
We observe that, onboard an embodied platform, the sensor suite used to capture such scenes itself provides a strong, annotation-free \MOD{source of supervision}.
A modern LiDAR--inertial--visual odometry system (e.g., FAST-LIVO~\cite{zheng2022fastlivo}) \MOD{produces a sequence of RGB images together with accurate per-frame camera poses and a globally consistent 3D point cloud as it traverses the environment in a single pass}.
The point cloud itself contains no semantics, but \MOD{each 3D point can be observed across multiple images}, so the point cloud can establish dense and geometrically validated correspondences across views.
If different views conflict on the predicted category of a certain point, multi-view fusion can arbitrate; once arbitration is complete, the consensus label can be projected back into each image as a training target~\cite{9350839}. Therefore, 3D geometry acts as a consistency memory, converting the model's own noisy multi-view predictions into a coherent supervisory signal \MOD{without requiring human annotations}.

\MOD{Driven by} this motivation, we propose \method, an annotation-free self-supervised multi-view consistency adaptation framework \MOD{built upon vision--LiDAR fusion}.
We formalize model adaptation as an Expectation--Maximization process, in which the semantic label of each 3D point is treated as a latent variable.
In the E-step, we first establish calibrated image--point-cloud correspondences, filter out occlusion-induced incorrect matches via a min-filter local depth check, and perform per-point majority voting across predictions \MOD{for each 3D point observed across different views}.
Next, the fused 3D labels are reprojected onto the images and converted into dense pseudo-labels via a mask-prompt mechanism: the 2D model provides region boundaries, and the 3D voting results assign region semantics.
In the M-step, we use the generated pseudo-labels to fine-tune the final layers of the DINOv3 backbone~\cite{simeoni2025dinov3} \MOD{with LoRA~\cite{hu2022lora}}.
Alternating between the E-step and M-step enables the joint optimization of implicit 3D semantic estimates and scene-adapted visual backbone representations, without relying on human annotations, \MOD{and yields} more accurate and consistent 2D predictions within the target scene.

The key contributions of our work are summarized below:
\begin{itemize}
\item We propose \method, a vision--LiDAR fusion framework for self-supervised multi-view consistent adaptation, which improves both segmentation accuracy and cross-view semantic consistency \MOD{in target scenes}.
\item We design a high-quality pseudo-label generation pipeline built upon \MOD{registered 3D point clouds and multi-view RGB images}.
\item \method\ operates without human annotations throughout all stages and does not require \MOD{re-adaptation of downstream task heads}, \MOD{which supports favorable scalability}.
\end{itemize}

\section{Related Work}
\label{sec:related}

Reliable semantic segmentation in a target 3D scene requires both accurate predictions under scene-specific appearance variations and consistent predictions across viewpoints. We therefore review target-scene adaptation and cross-view consistency enhancement methods, with a focus on how they derive supervision from unlabeled observations and leverage spatial relationships to refine visual predictions.

\subsection{Target-scene adaptation}

Numerous methods have been developed to boost segmentation accuracy for a given target scene, and most \MOD{perform test-time adaptation or self-training using target-domain data}~\cite{10203295,hoyer2023mic,Tranheden2020DACSDA,chen2022contrastive}.
SHOT~\cite{liang2020shot} retains the source-trained classifier and adapts the feature extractor via information maximization and pseudo-labeling.
Tent~\cite{wang2021tent} leaves the network architecture untouched and updates only normalization parameters by minimizing prediction entropy over test batches.
CoTTA~\cite{wang2022cotta} stabilizes repeated test-time adaptation updates using a teacher--student framework and continual data augmentation.
By contrast, other domain-adaptive segmentation methods reduce the domain gap via self-training and multi-resolution training; DAFormer~\cite{hoyer2022daformer} and HRDA~\cite{hoyer2022hrda} are representative examples.
DAFormer adopts a teacher-student self-training scheme with pseudo-labels, while HRDA further enhances it with multi-resolution context modeling.

These methods do improve per-pixel accuracy within the target scene, yet their objective operates at the single-image level: they increase the model’s confidence for the current input, yet lack a mechanism to associate predictions of the same physical point across different images.
Consequently, when the same physical surface receives conflicting semantic labels under different viewpoints, these methods lack cross-view cues to resolve such discrepancies.
\MOD{We share their core goal of improving 2D segmentation accuracy on target scenes, while introducing cross-view consistency across multi-view observations as an auxiliary supervision signal}.

\subsection{Cross-view consistency enhancement.} 

A separate line of research directly targets cross-view consistency for 2D foundation models, either by strengthening cross-view feature correspondences or by introducing multi-view architectures.
\citet{you2025multiview} fine-tune features with a correspondence-ranking objective and show that even a single update on a synthetic object improves 3D correspondence learning; the APE/PCDP protocol \MOD{they propose} is adopted as our geometric benchmark for evaluating feature consistency.
Multi-View Foundation Models~\cite{segre2025mvfoundation} introduce camera-conditioned spatial adapters so that features encode view-dependent geometric relations during inference, while MV-SAM~\cite{jeong2026mvsam} leverages pointmap-based 3D embeddings to align image features and prompts for multi-view segmentation.
FiT3D~\cite{yue2024fit3d} advances this direction further: rather than adjusting features or attaching lightweight adapters, it fuses image features into 3D Gaussians~\cite{kerbl3Dgaussians} and renders the output as supervision to fine-tune a 2D feature extractor, \MOD{creating a closed loop between the 3D representation and the 2D model}, rather than applying isolated modifications to either component.

However, whether through feature fine-tuning or the fusion of encoded viewpoint or pointmap information with visual features~\cite{gong2026samv}, these approaches primarily operate at the feature level without accounting for the downstream task and therefore fail to preserve compatibility between the updated features and the original downstream task head.
Drawing on the optimization strategy of FiT3D, our MVC-EM integrates visual and LiDAR information and treats per-point semantic labels as latent variables.
By alternating between semantic label estimation and visual backbone optimization, it provides supervision for target-scene adaptation \MOD{while avoiding re-adaptation of the downstream segmentation head}.

\section{\MOD{Method}}
\label{sec:method}

\subsection{Problem Setup and Overview}
A single capture of a novel scene is provided: a set of $V$ posed RGB images $\{\vect{I}_v\}_{v=1}^{V}$ with known intrinsics and extrinsics, and a globally registered 3D point cloud $\set{P}=\{\vect{p}_n\}_{n=1}^{N}$, \MOD{all acquired by a LiDAR--inertial--visual sensor rig}.
A pretrained 2D segmentation model $f_{\boldsymbol{\theta}}=(g_{\boldsymbol{\theta}}, h)$ is also provided, consisting of a DINOv3 backbone $g_\theta$ and a Mask2Former~\cite{cheng2022mask2former} head $h$, \MOD{defined over a label set with $C$ categories}.
\emph{No semantic ground truth is available.}
The objective is to adapt this model to the scene by updating $g_\theta$, so that its predictions become both more accurate and \MOD{semantically consistent across views}.

\method\ alternates \MOD{between} two steps (Fig.~\ref{fig:overview}):
\begin{itemize}
  \item \textbf{E-step (consensus pseudo-labeling).} \MOD{With the current model weights},
  predictions are generated for every view \MOD{and} back-projected onto
  \MOD{$\set{P}$} after \MOD{occlusion filtering},
  multi-view votes are fused into a single label per
  3D point, and the consensus is projected back through a mask-prompt region
  vote to produce a pseudo-label map $\hat{\vect{Y}}_v$ per image.
  \item \textbf{M-step (parameter-efficient fitting).} The pseudo-labels
  \MOD{$\{\hat{\vect{Y}}_v\}$} are used to fine-tune LoRA adapters inserted into the backbone,
  \MOD{while} the original backbone weights and segmentation head remain frozen.
\end{itemize}

Projection geometry (pixel--point correspondences) is computed \emph{once}
and cached, \MOD{whereas} occlusion filtering and all downstream operations depend on
\MOD{the current 2D prediction}
and are therefore recomputed each round.

\begin{figure}[!t]
  \centering
  \includegraphics[width=1.0\linewidth]{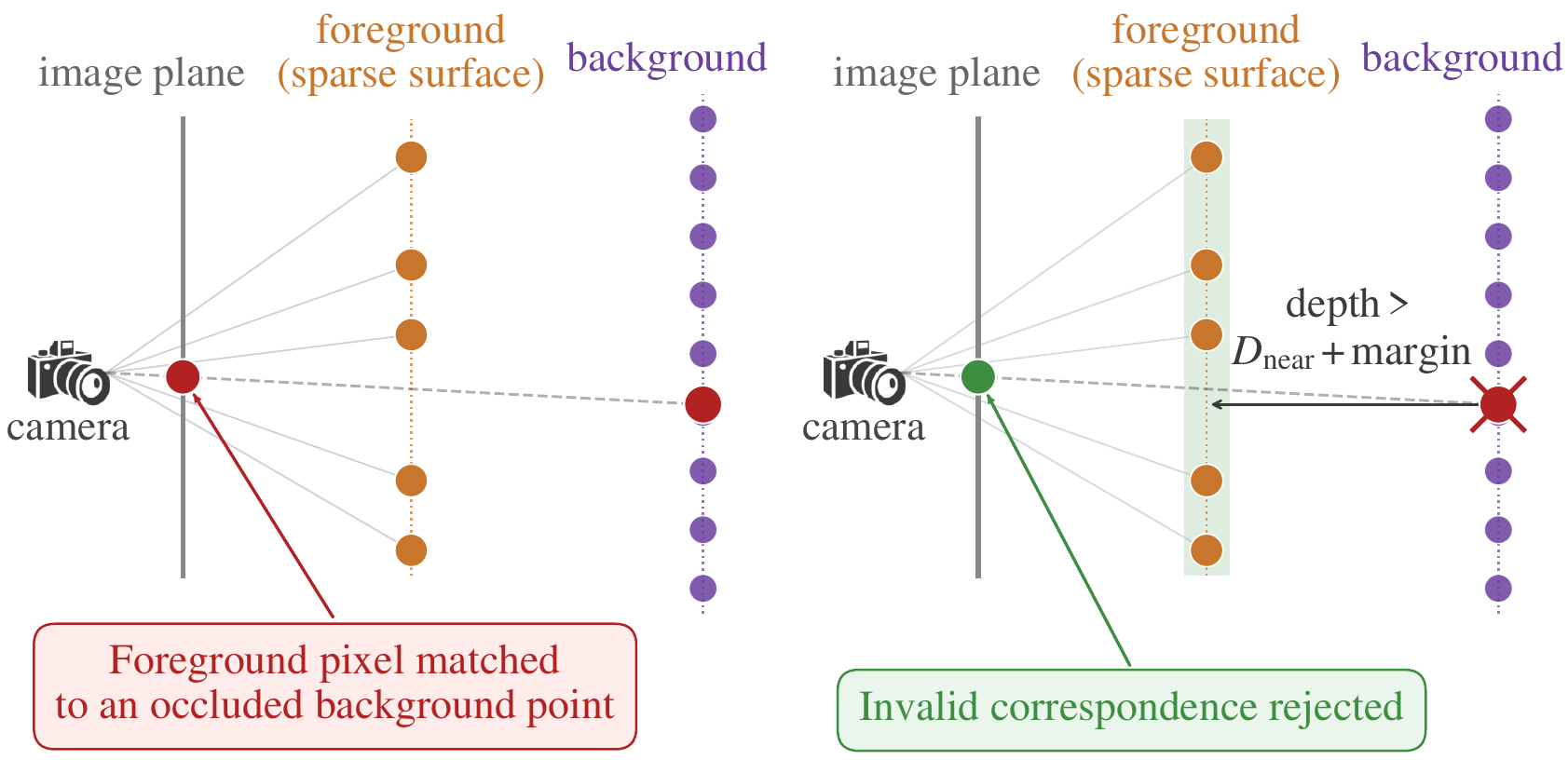}
  \caption{Occlusion ambiguity in \MOD{sparse point cloud} projection. Left: a
  background point projects into a foreground image region through a
  sampling gap, producing a geometrically plausible
  \MOD{correspondence that is invalid due to occlusion}.
  Right: nearby same-class samples provide a local
  foreground-depth reference for rejecting the background correspondence
  in this view. Sampling gaps do not imply physical holes in the surface.}
  \label{fig:mf-occlusion}
\end{figure}

\begin{figure*}[!t]
  \centering
  \includegraphics[width=1.0\linewidth]{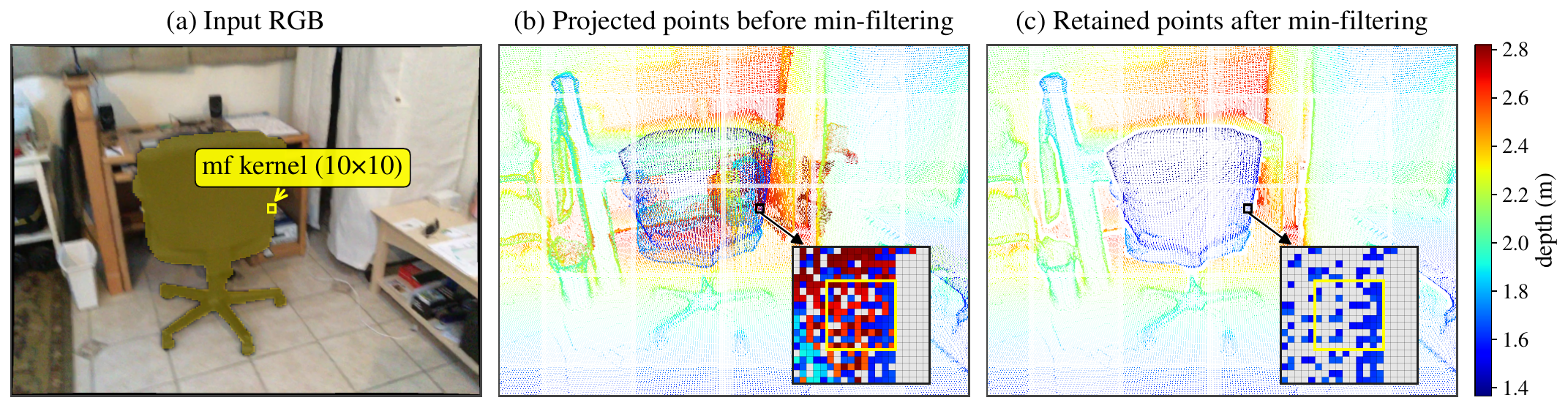}
  \caption{Class-aware local minimum-depth filtering on a ScanNet frame.
  (a) Input RGB image with the predicted class mask highlighted.
  (b) Projected points before min-filtering, including background points
  that project into the foreground image region through sparse sampling
  gaps. (c) Retained points after min-filtering. Both depth views use the
  same color scale in meters. The insets compare the same local
  neighborhood before and after filtering: nearby same-class samples
  provide a foreground-depth reference, allowing deeper, likely occluded
  correspondences to be rejected under the depth criterion in the text.
  }
  \label{fig:mf-pipeline}
\end{figure*}

\subsection{Occlusion-Aware Multi-View Projection}
\label{sec:proj}

Projecting the registered point cloud $\set{P}$ into a calibrated image establishes which image pixel each point maps to, but it does not show whether that point is in front of or behind the surface visible at that pixel.
Because the foreground surface is sparsely sampled in the point cloud, an occluded background point can \MOD{project through} a gap between foreground samples \MOD{into} the foreground object's image region (Fig.~\ref{fig:mf-occlusion}, left).
If the pixel label is transferred directly, the predicted foreground category is assigned to this background point, introducing erroneous votes into subsequent multi-view label fusion.
Simply retaining the closest projected point at each pixel \MOD{can also fail} when no foreground point was sampled there, \MOD{as} the closest available point can still be an occluded background point.
\MOD{A} class-aware local minimum-depth filter (min-filter) \MOD{is therefore used} to identify and reject such correspondences before label transfer.

\paragraph{Mask-guided local depth comparison.}
For view $v$, let $S_v(\vect{u})$ be the model's predicted semantic class at pixel $\vect{u}$, and let $\pi_v(\vect{p}_n)$ denote the projected pixel of point $\vect{p}_n$.
For a pixel $\vect{u}$ within a predicted class mask in view $v$, the projection correspondences identify the 3D points $\vect{p}_n$ that project to this location, i.e., $\pi_v(\vect{p}_n)=\vect{u}$.
For each such point, its depth $z_{v,n}$ in the camera coordinate system of view $v$ \MOD{is compared} with a local same-class depth reference to determine whether it is likely occluded.

Points associated with a mask may belong either to the visible surface or to an occluded background surface.
Moreover, different parts of a single mask can span a substantial depth range, as on a slanted wall.
Comparing \MOD{each point's depth} with the minimum depth of the entire mask \MOD{could} therefore reject valid distant regions.
Instead, \MOD{each point's depth is compared with the minimum depth of} nearby samples in a sliding $k\times k$ image neighborhood, restricted to the same predicted class.
This restriction follows the semantic mask, not ground-truth object identity.

\MOD{The projected points are first rasterized} into a nearest-depth buffer $D_v(\vect{u})$, \MOD{by} taking the minimum depth among points at each pixel and setting unoccupied pixels to $+\infty$.
The local reference is \begin{equation} D_{\mathrm{near},v}(\vect{u})=\min_{\substack{\vect{w}\in\set{N}_k(\vect{u})\\ S_v(\vect{w})=S_v(\vect{u})}} D_v(\vect{w}), \end{equation} where $\set{N}_k(\vect{u})$ is the square neighborhood centered at $\vect{u}$.
Thus, even when a foreground sample is missing at the query pixel, nearby same-class samples can supply a foreground-depth estimate (Fig.~\ref{fig:mf-occlusion}, right).

\paragraph{Kernel size and rejection threshold.}
The neighborhood size \MOD{is set according to} the projected point spacing: \begin{equation} \begin{aligned} k_0 &= \operatorname{round}(f_x s\kappa/\bar d),\\ k &= \operatorname{clip}\bigl(k_0,\,10,\,k_{\max}\bigr), \end{aligned} \end{equation}
\MOD{where} $s$ is the median nearest-neighbor point spacing, $f_x$ is the horizontal focal length in pixels, $\bar d$ is the median projected depth, and $\kappa$ controls \MOD{the} neighborhood scale.

For each point, \MOD{let} $d_n=D_{\mathrm{near},v}(\pi_v(\vect{p}_n))$.
Its correspondence is rejected when $d_n$ is finite and \begin{equation} z_{v,n}>d_n+\max(m_{\mathrm{abs}},\,m_{\mathrm{rel}}d_n). \end{equation}
This is equivalent to requiring both $z_{v,n}>d_n+m_{\mathrm{abs}}$ and $z_{v,n}>d_n(1+m_{\mathrm{rel}})$, \MOD{as implemented}.
The absolute margin tolerates small depth discrepancies, while the relative margin scales the tolerance with depth, \MOD{and rejection requires the depth difference to exceed the larger margin}.
If no finite local reference exists, this test does not reject the point.
\MOD{Filtering} removes correspondences in this view rather than deleting points from the 3D cloud.

\paragraph{Correspondences for semantic fusion.}
Figure~\ref{fig:mf-pipeline} illustrates mask-guided point selection, local depth comparison, and occlusion filtering.
The enlarged \MOD{views before and after filtering} show the removal of likely occluded background projections.
Retained correspondences supply the semantic votes in Sec.~\ref{sec:estep}.
The occlusion filter suppresses background leakage into foreground image regions during multi-view point-cloud fusion, \MOD{and} visual comparisons are provided in Appendix~\ref{app:occlusion-comparisons}.

\subsection{E-step: Multi-View Consensus Pseudo-Labels}
\label{sec:estep}

\paragraph{Per-point majority fusion.}
For view $v$, the model outputs a predicted mask image, which is restored to the original image resolution through nearest-neighbor upsampling.
For each \MOD{point $\vect{p}_n$ retained by the occlusion filter}, \MOD{the label at its projected pixel is read to update} a per-class vote histogram $\vect{h}_n\in\mathbb{N}^{C}$ and an observation count $o_n$.
The per-point confidence is $c_n = \max_k \vect{h}_n[k]/o_n$.
\MOD{Voting is performed independently at each point}: \begin{equation} l_n = \arg\max_k \vect{h}_n[k], \quad \text{if } c_n\ge\tau \text{ and } o_n\ge o_{\min}. \end{equation}
Here, $\tau$ is the minimum confidence threshold, specifying the required fraction of votes for the majority class, and $o_{\min}$ is the minimum observation count, specifying how many \MOD{views with a retained correspondence} must contribute a vote to the point.
Points that fail either threshold remain unlabeled.

\paragraph{Mask-prompt region voting.}
Sparse 3D points alone \MOD{may not provide sufficient supervision to preserve boundaries in dense image predictions}.
\MOD{The method therefore combines} the \emph{boundaries} \MOD{predicted by the model} with the \MOD{semantics} of the 3D consensus.

To \MOD{reduce the risk of} majority voting in large semantic regions overwhelming local structures, \MOD{the voting regions are further refined} using SLIC superpixels~\cite{6205760} computed from the RGB image.
Each region consists of pixels within the same superpixel that share the same predicted semantic class.
Thus, predicted semantic boundaries constrain the class extent of each region, while the superpixel partition further limits the voting extent within a class, allowing 3D consensus labels to correct 2D predictions at a more local scale.
For each resulting region, \MOD{the labels of the fused 3D points that project into it are tallied}.
\MOD{The region is relabeled with the majority class label if it} contains at least $\rho$ projected points and \MOD{the fraction of votes for the majority class} exceeds an agreement threshold $\alpha$, \MOD{and the model prediction is retained otherwise}.
A small set of classes with no LiDAR \MOD{returns} (e.g., sky) is excluded from 3D overwriting entirely, \MOD{with the model's own predictions retained for these classes}.
\MOD{An illustration} of this processing pipeline is provided in Appendix~\ref{app:mask-prompt}.

\subsection{M-step: Parameter-Efficient Fine-Tuning}
\label{sec:mstep}
\MOD{The} DINOv3 backbone and segmentation head \MOD{are frozen}, and LoRA adapters of rank $r$ \MOD{are injected} into the attention projections of the last $L$ transformer blocks, \MOD{with only the LoRA parameters trained}.
\MOD{Pixel-wise cross-entropy is minimized} against \MOD{$\hat{\vect{Y}}_v$}, excluding unlabeled pixels from the loss: 
\MOD{
\begin{equation}
\begin{aligned}
  \mathcal{L}_{\text{CE}} &= \frac{1}{|\Omega|}\sum_{\vect{u}\in{\Omega}}
    \mathrm{CE}\!\left(f_{\boldsymbol{\theta},\boldsymbol{\phi}}(\vect{I}_{v,\vect{u}}),\; \hat{Y}_{v,\vect{u}}\right),\\
  \Omega &= \{\vect{u}: \hat{Y}_{v,\vect{u}}\neq\textrm{ignore}\}.
\end{aligned}
\end{equation}
}
\MOD{Training uses} AdamW, a warm-up one-cycle schedule, and gradient clipping.

\paragraph{Iterative coupling of the E- and M-steps.}
The E-step aggregates predictions from multiple views through shared 3D point correspondences, rather than using each view's prediction directly as its own training target.
When a majority of the retained observations predict the correct category, per-point voting can suppress errors in individual views.
The M-step then adapts the backbone representations to the resulting consensus pseudo-labels.
Updated representations produce new multi-view predictions for the next E-step, allowing point-label estimation and backbone adaptation to reinforce each other across rounds.
This coupling is intended to improve cross-view consistency, but does not guarantee correct pseudo-labels or convergence, \MOD{as} systematic errors shared across views can persist and be reinforced during adaptation.

\begin{algorithm}[t]
\caption{MVC-EM training procedure}
\label{alg:mvem}
\begin{algorithmic}[1]
\State \textbf{Input:} images \MOD{$\boldsymbol{\{\vect{I}_v\}}$}, point cloud $\set{P}$, poses, pretrained \MOD{$f_{\boldsymbol{\theta}}$}
\State Precompute pixel--point projections and cache them
\State Initialize LoRA \MOD{$\boldsymbol{\phi}\!\leftarrow\!\mathbf{0}$}
\For{round $r = 1 \dots R$}
  \State \textbf{E-step:} predict all views with \MOD{$f_{\boldsymbol{\theta},\boldsymbol{\phi}}$} and apply the min-filter
  \State Accumulate per-point votes and perform majority fusion
  \State Generate dense pseudo-labels with mask-prompt region voting
  \State \textbf{M-step:} update \MOD{$\boldsymbol{\phi}$} with AdamW using $\mathcal{L}_{\text{CE}}(\hat{\vect{Y}}_v)$ and save the checkpoint with the lowest validation loss
  \State Restore the \MOD{checkpoint with the lowest validation loss} and clear optimizer state

  \State Stop early if the \MOD{round's best} validation loss \MOD{does not improve on the best loss from previous rounds}
\EndFor
\State \textbf{return} the best LoRA parameters \MOD{$\boldsymbol{\phi}^{\star}$}
\end{algorithmic}
\end{algorithm}

\paragraph{Round scheduling and checkpoint selection.}
Each round regenerates its labels from \MOD{the checkpoint with the lowest validation loss} rather than from \MOD{the final weights of the previous round}.
Before round $r{>}1$, \MOD{that checkpoint is reloaded, and} \emph{\MOD{the optimizer state is cleared}}.
\MOD{New pseudo-labels can change the loss landscape, so momentum accumulated using the previous labels may be less suitable for the next round}.
\MOD{Restarting from the checkpoint with the lowest validation loss is intended to limit the propagation of errors from an overfitted round}.
Two levels of validation-based stopping bound the loop: \MOD{early stopping within each round} ends a round once the validation loss plateaus, and round-level early stopping terminates the EM loop entirely when a round's best validation loss no longer improves on the historical best.
The global best validation loss is maintained across rounds rather than reset per round, so the checkpoint the next E-step starts from \MOD{has the lowest validation loss observed so far}.



\subsection{Overall MVC-EM procedure}
The complete training procedure combines the occlusion-aware projection, multi-view consensus estimation, and parameter-efficient adaptation described above.
As summarized in Algorithm~\ref{alg:mvem}, the E-step generates pseudo-labels from the current multi-view predictions, and the M-step updates only the LoRA parameters using these pseudo-labels.
The two steps are repeated for \MOD{up to} a fixed number of rounds or until the validation-based stopping criterion is met.

\section{Experiments}
\label{sec:exp}

\subsection{Setup}

\paragraph{Hardware.}
Multi-view \HL{data} are collected with a LiDAR--inertial--visual rig \HL{comprising} a \textit{Livox Avia LiDAR}, an \textit{MV-CA013-21UC} industrial camera with an \textit{MVL-HF0628M-6MPE} lens(6 mm focal length), and an \textit{NVIDIA Orin~NX} onboard computer running FAST-LIVO~\cite{zheng2022fastlivo} for pose and point-cloud estimation. 

\paragraph{Datasets.}
\HL{The method is evaluated} on 50 scenes randomly sampled from ScanNet~\cite{dai2017scannet}, using the provided RGB-D sequences, camera poses, and 2D/3D semantic annotations.
ScanNet contains RGB-D reconstructions rather than LiDAR scans.
\HL{The input point cloud is constructed} by reading the vertex coordinates of each scene's official full-resolution reconstructed mesh, without using mesh connectivity or resampling its surfaces.
These vertices provide the shared scene geometry for multi-view projection and label fusion.
Segmentation accuracy is evaluated using the official filtered 2D annotations and annotated simplified mesh.

Beyond the public benchmark, \HL{the complete system is deployed} on \HL{a} LiDAR--camera platform to collect an office scene and a drone-based flight arena scene, without ground-truth supervision (Sec.~\ref{sec:qual-deploy}).

\paragraph{Model and training.}
\HL{The model uses} the pretrained DINOv3 ViT-7B/16 backbone with its officially released Mask2Former (M2F) segmentation head.
The head was trained on ADE20K and predicts its $C{=}150$ semantic categories.
This output vocabulary is retained throughout scene adaptation, \HL{and} the ScanNet-20 mapping is applied only when evaluating segmentation results.
\HL{The} original backbone weights and the segmentation head \HL{are frozen}, and only LoRA parameters (rank $8$, $\alpha{=}16$) \HL{are adapted} within the last $6$ backbone blocks.
EM runs \HL{for} up to $5$ rounds with up to $30$ \HL{training epochs per round}.
\HL{Training uses AdamW with a learning rate of $10^{-4}$ and weight decay of $0.01$, a one-cycle learning-rate schedule with warm-up, and a gradient-clipping threshold of $1.0$}.
\HL{The image size is $896$, and $25\%$ of frames are held out for validation and early stopping}.
Further parameter selection and ablation studies are included in Appendix~\ref{app:occlusion-ablation}.

\begin{figure}[!t]
  \centering
  \includegraphics[width=\columnwidth]{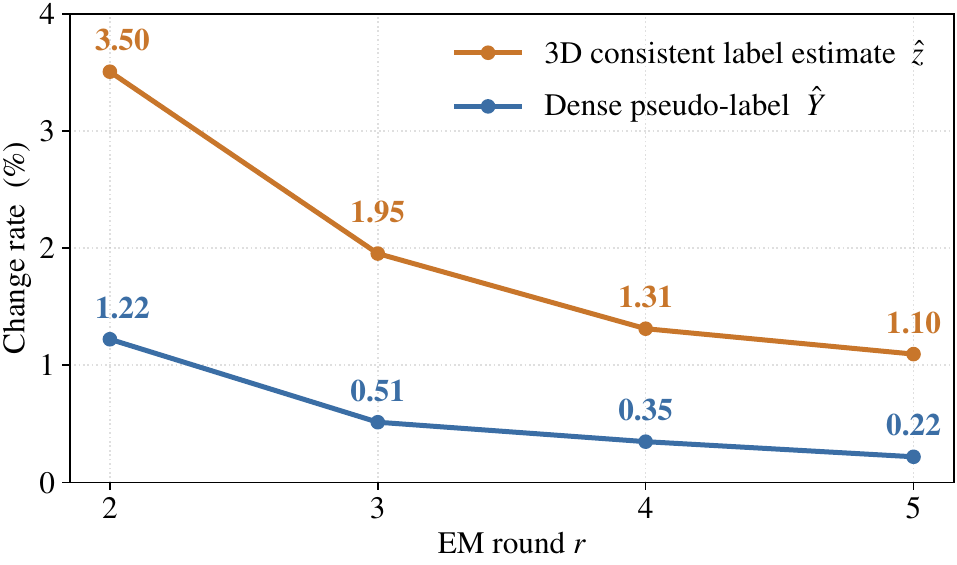}
  \caption{Mean round-to-round change rates of the 3D consensus labels
  (orange) and dense pseudo-labels (blue) on ScanNet. Each point is averaged
  over scenes with a recorded value for that round.}
  \label{fig:em-convergence}
\end{figure}

\begin{figure*}[!t]
  \centering
  \includegraphics[width=0.99\textwidth]{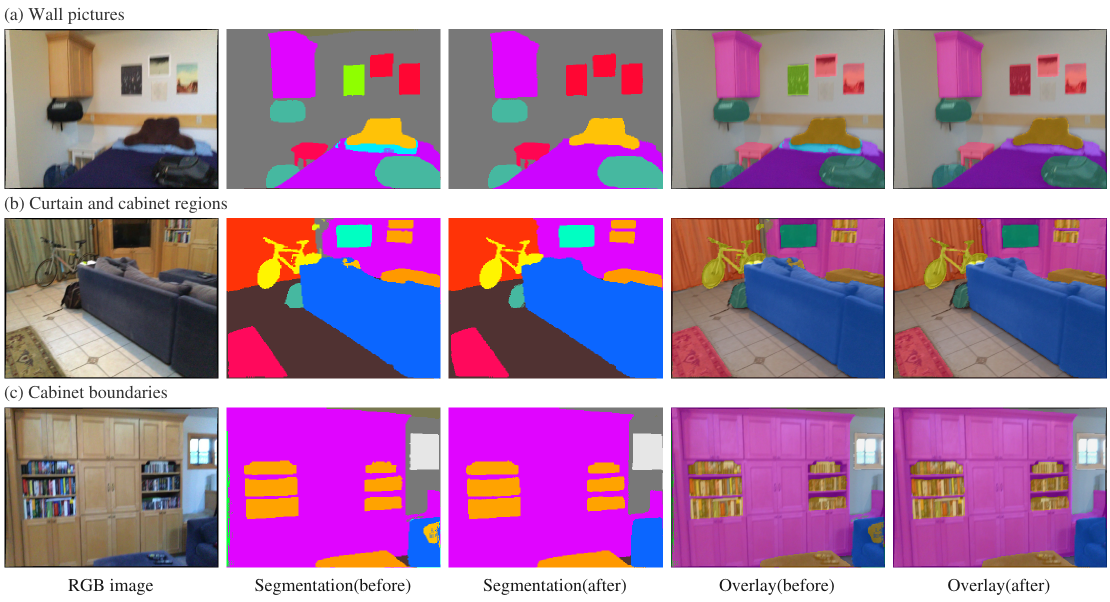}
  \caption{Qualitative ScanNet segmentation before and after \method
  adaptation. Columns show the RGB image, segmentation before and after
  adaptation, and the corresponding overlays. (a) Labels of wall pictures
  become more consistent. (b) Predictions around the curtain and cabinet
  regions are refined. (c) Cabinet boundaries are more clearly delineated.
  Colors denote semantic classes, with the same palette used before and
  after adaptation.}
  \label{fig:qual-scannet}
\end{figure*}

\subsection{ScanNet: Convergence, Accuracy, and Cross-View Consistency}
\label{sec:scannet}
\HL{The evaluation uses} ground truth from the 50 ScanNet scenes \HL{to assess} MVC-EM in terms of iterative convergence, segmentation accuracy, and cross-view segmentation consistency.
\HL{The reported results are} arithmetic means of the corresponding per-scene metrics.

\paragraph{\HL{Stabilization of the latent labels.}}
The EM procedure relies on a feedback loop in which each M-step updates the model from the current latent labels, and the updated model in turn produces \HL{the predictions used by} the next E-step.
\HL{The stability of these estimates is therefore assessed} across rounds by measuring their change between consecutive \HL{rounds}.
Let $l_n^{(r)}$ be the 3D consensus label of point $n$ at round $r$.
\HL{The} 3D consensus point-label change rate $\delta_l^{(r)}$ \HL{is computed} from round $r-1$ to round $r$, which is also the normalized Hamming distance over points with valid labels in both rounds: 
\HL{
\begin{equation} \begin{aligned} \mathcal{S}_r &= \{n : l_n^{(r-1)}, l_n^{(r)} \text{ are valid}\},\\ \delta_l^{(r)} &= \frac{|\{n\in{\mathcal{S}}_r : l_n^{(r)}\ne l_n^{(r-1)}\}|}{|{\mathcal{S}}_r|}. \end{aligned} \label{eq:point-label-change} \end{equation}}
Let \HL{$\vect{u}$} denote a 2D pixel coordinate.
\HL{Changes are also measured} in the dense pseudo-labels \HL{$\hat{\vect{Y}}_v^{(r)}$} for view $v$ over the union of pixels labeled in either round: 
\HL{\begin{equation} \begin{aligned} {\mathcal{U}}_r &= \{(v,\vect{u}) : \hat{\vect{Y}}_v^{(r-1)}(\vect{u}) \text{ or } \hat{\vect{Y}}_v^{(r)}(\vect{u}) \text{ is valid}\},\\ \delta_Y^{(r)} &= \frac{1}{|{\mathcal{U}}_r|}\sum_{(v,\vect{u})\in{\mathcal{U}}_r}\mathbf{1}[\hat{\vect{Y}}_v^{(r)}(\vect{u})\ne\hat{\vect{Y}}_v^{(r-1)}(\vect{u})]. \end{aligned} \label{eq:pseudo-label-change} \end{equation}}
Both change rates decrease over the course of adaptation (Fig.~\ref{fig:em-convergence}), showing that successive 3D consensus labels and dense pseudo-labels become more stable.
This observed stabilization is consistent with the intended iterative refinement of labels and model parameters.

\paragraph{Segmentation accuracy.}
\HL{The} original DINOv3--Mask2Former model \HL{is compared} with its MVC-EM-adapted counterpart, \HL{using the adapted checkpoint with the lowest validation loss for each scene}.

As summarized in Table~\ref{tab:miou}, MVC-EM achieves a higher mean per-scene mIoU, indicating that the multi-view adaptation improves semantic segmentation accuracy on \HL{the 50 evaluated ScanNet scenes}.
As a complement to the quantitative results, Fig.~\ref{fig:qual-scannet} shows qualitative ScanNet segmentation comparisons before and after MVC-EM adaptation, \HL{and} additional comparisons are provided in Appendix~\ref{app:scannet-qualitative}.

\begin{table}[!t]
  \centering
  \small
  \setlength{\tabcolsep}{3pt}
  \begin{tabular*}{\columnwidth}{@{\extracolsep{\fill}}cccc@{}}
    \toprule
    Metric (\%) $\uparrow$ & Original & MVC-EM & Gain (pp) \\
    \midrule
    2D mIoU & 61.91 & 64.31 & $+2.40$ \\
    \bottomrule
  \end{tabular*}
  \caption{Final 2D segmentation accuracy on ScanNet. We compute mIoU
  separately for each scene and report the arithmetic mean over 50 scenes.}
  \label{tab:miou}
\end{table}

\begin{figure}[!t]
  \centering
  \includegraphics[width=\columnwidth]{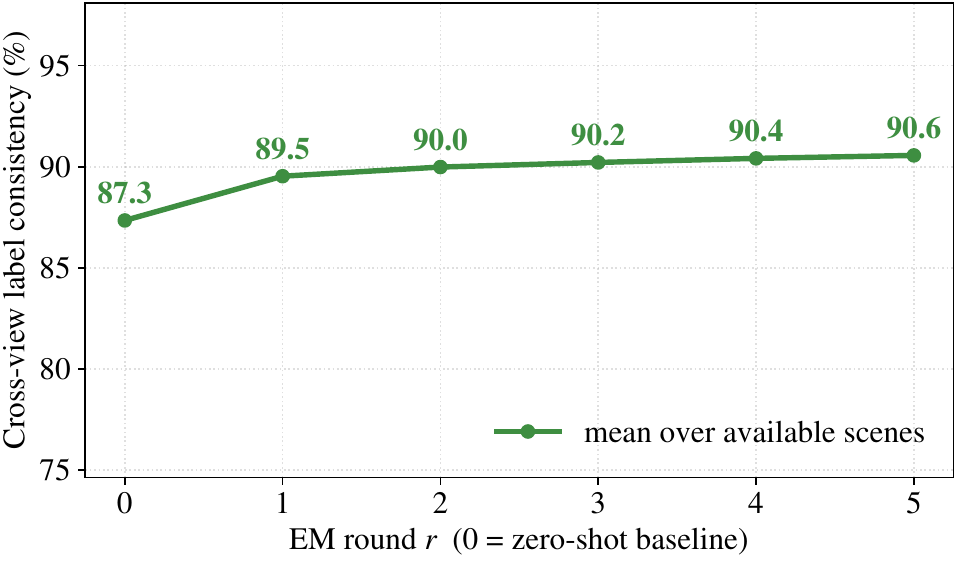}
  \caption{Mean cross-view semantic label purity over EM rounds on the
  ScanNet scenes. Each point averages the scenes with a recorded value for
  that round.}
  \label{fig:consistency}
\end{figure}

\begin{table*}[!t]
  \centering
  \small
  \begin{tabular*}{\textwidth}{@{\extracolsep{\fill}}ccccc}
    \toprule
    Dataset & Metric & Original DINOv3 + M2F & MVC-EM fine-tuned DINOv3 + M2F & Improvement \\
    \midrule
    \multirow{3}{*}{ScanNet} & APE (px) $\downarrow$ & 222.64 & 197.91 & $\downarrow 11.1\%$ \\
    & PCDP@0.05 (\%) $\uparrow$ & 33.40 & 31.83 & $\downarrow 1.58$ pp \\
    & PCDP@0.10 (\%) $\uparrow$ & 46.08 & 46.39 & $\uparrow 0.31$ pp \\
    \midrule
    \multirow{3}{*}{Office} & APE (px) $\downarrow$ & 60.76 & 56.09 & $\downarrow 7.7\%$ \\
    & PCDP@0.05 (\%) $\uparrow$ & 70.39 & 68.18 & $\downarrow 2.21$ pp \\
    & PCDP@0.10 (\%) $\uparrow$ & 81.78 & 82.51 & $\uparrow 0.73$ pp \\
    \midrule
    \multirow{3}{*}{Flight arena} & APE (px) $\downarrow$ & 106.82 & 85.71 & $\downarrow 19.8\%$ \\
    & PCDP@0.05 (\%) $\uparrow$ & 68.22 & 71.95 & $\uparrow 3.73$ pp \\
    & PCDP@0.10 (\%) $\uparrow$ & 74.89 & 79.24 & $\uparrow 4.35$ pp \\
    \bottomrule
  \end{tabular*}
  \caption{Feature alignment before and after MVC-EM adaptation. APE improvements are relative reductions;
  PCDP changes are absolute percentage-point differences.}
  \label{tab:feature-consistency}
\end{table*}

\paragraph{Cross-view feature and semantic consistency.}
\HL{The consistency of the backbone network is evaluated} before and after fine-tuning using the Average Projection Error (APE) and the Percentage of Correctly Dense-matched Points (PCDP).
APE is the mean pixel distance between a feature match and the corresponding location given by 3D geometry, \HL{with a lower value indicating that matched locations are closer to their geometry-derived correspondences}.
PCDP@$\alpha$ is the fraction of matches whose error is below $\alpha$ times the image size, so a higher value \HL{indicates a larger fraction of matches within that tolerance}.
Detailed definitions and computation procedures for APE and PCDP are provided in Appendix~\ref{app:metrics}.
In the ScanNet results of Table~\ref{tab:feature-consistency}, MVC-EM lowers APE.
PCDP improves at the more permissive $0.10$ threshold, while it decreases slightly at $0.05$.
Thus, the average matching error is reduced and a larger fraction of \HL{matches} meets the broader tolerance, although the stricter-threshold result does not improve.
\HL{These results show that the observed feature-alignment gains depend on the evaluation metric and tolerance}.

\HL{Consistency is also assessed} directly from the 2D semantic predictions.
Let \HL{${\mathcal{V}}_{n}^{(r)}$} be the views in which 3D point $n$ has a valid \HL{prediction from a retained correspondence} at round $r$, and let $y_{n,v}^{(r)}$ be its predicted class in view $v$.
\HL{Points observed in at least two views are retained, and the per-scene purity is defined as} 
\HL{\begin{equation} \begin{aligned} {\mathcal{P}}^{(r)} &= \{n : |{\mathcal{V}}_{n}^{(r)}|\ge 2\},\\ q_n^{(r)} &= \frac{1}{|{\mathcal{V}}_{n}^{(r)}|}\max_c \sum_{v\in{\mathcal{V}}_{n}^{(r)}}\mathbf{1}[y_{n,v}^{(r)}=c],\\ C^{(r)} &= \frac{1}{|{\mathcal{P}}^{(r)}|}\sum_{n\in{\mathcal{P}}^{(r)}} q_n^{(r)}. \end{aligned} \label{eq:cross-view-purity} \end{equation}}

The increase in purity in Fig.~\ref{fig:consistency} indicates \HL{a larger mean fraction of views supporting the most frequent predicted class at each 3D point}.
This metric complements APE/PCDP, \HL{as} APE/PCDP measure feature correspondence in the backbone, whereas purity measures the consistency of the resulting 2D semantic predictions.

\subsection{Real-World Consistency and Qualitative Deployment}
\label{sec:qual-deploy}
\HL{Beyond annotated benchmarks, the complete pipeline is applied unchanged to an indoor office capture and a drone-based flight arena capture collected with a LiDAR--camera rig}.
\HL{These captures have \emph{no semantic ground truth} and are used to demonstrate end-to-end operation on real deployment data}.
\HL{Feature-level consistency is evaluated} using the same geometry-based protocol as for ScanNet.

As shown by the Office and Flight arena rows in Table~\ref{tab:feature-consistency}, APE decreases in both captures, while PCDP@$0.10$ increases in both.
PCDP@$0.05$ decreases for office capture but increases for the flight arena capture.
The consistent reduction in average projection error and gains at the broader matching tolerance support improved \HL{average} spatial alignment of the adapted backbone.

Across both captured scenes, MVC-EM \HL{shows qualitative improvements in semantic segmentation}.
Qualitative visualizations are provided in Appendix~\ref{app:self-collected-qualitative}.

\section{Conclusion, \HL{Limitations and Future Work}}
\label{sec:conclusion}
\paragraph{\HL{Conclusion.}}

This paper presents \method, a self-supervised adaptation framework built upon vision--LiDAR fusion.

\HL{The framework uses geometric correspondences} provided by point clouds to establish multi-view semantic consensus, and \HL{alternates between updating 3D semantic estimates and LoRA parameters} within EM iterations.

On \HL{the 50 evaluated ScanNet scenes}, \method improves the mean per-scene 2D segmentation mIoU from \(61.9\%\) to \(64.3\%\) after scene adaptation.
Qualitative results on ScanNet and real LiDAR--camera captures further suggest improved segmentation quality and more consistent semantic predictions across views.
\method demonstrates that multi-view consistency can be a source of supervision for semantic segmentation, offering a practical path toward more accurate and spatially consistent semantic scene understanding.

\paragraph{\HL{Limitations and Future Work.}}
The quality of \HL{\method's} pseudo-labels depends on the accuracy of the fused 3D semantic point cloud.
\HL{The} current fusion strategy \HL{assigns equal weight to retained predictions from different views} and does not explicitly \HL{use} per-view image quality to modulate fusion weights, motivating the development of adaptive view-aware fusion strategies.
Furthermore, the geometric correspondences and 3D semantic consensus constructed in this work are \HL{designed} for static scenes, and extending the framework to dynamic \HL{scenes is a direction} for future research.

\fi
\raggedbottom

{\small
  \bibliographystyle{ieeenat_fullname}
  \bibliography{references}
}

\clearpage
\onecolumn
\ClearShipoutPicture
\pagestyle{plain}
\appendix
\numberwithin{equation}{section}

\begingroup
\captionsetup[figure]{skip=3pt}
\begin{center}
  {\Large\bfseries \thetitle\par}
  \vspace{12pt}
  {\Large Appendix\par}
\end{center}

\section{Before-and-After Comparisons of Occlusion Filtering}
\label{app:occlusion-comparisons}

\begin{figure}[H]
  \centering
  \includegraphics[width=0.83\linewidth]{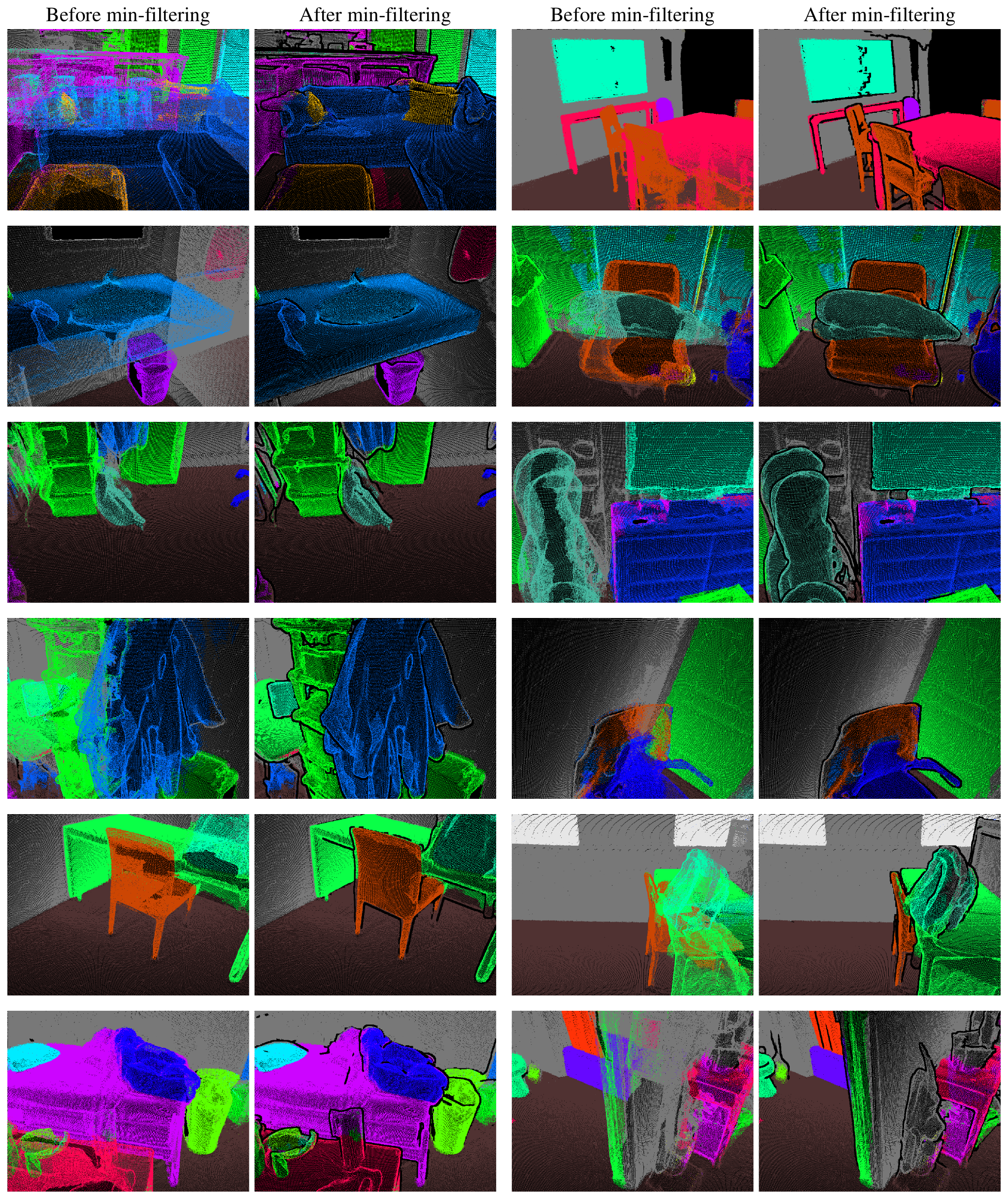}
  \caption{
  Multi-view fused point-cloud labels before and after min-filtering, projected into representative ScanNet frames. 
Each image shows the 3D consensus labels obtained by per-point majority fusion in the first EM round. Pixels without projected points are shown in black.
Without filtering, occluded background points that project into foreground image regions through sampling gaps \HL{contribute erroneous votes to semantic fusion}.
Min-filtering removes these correspondences before voting, \HL{reducing the resulting label contamination}.}
  \label{fig:mf-compare}
\end{figure}

Complementing the discussion of correspondences for semantic fusion in Sec.~\ref{sec:proj}, Fig.~\ref{fig:mf-compare} compares the multi-view fused point-cloud labels obtained before and after min-filtering and projected into additional ScanNet frames.

\section{Further Experimental Settings and Ablations}
\label{app:occlusion-ablation}

\paragraph{Implementation details.}
This paragraph specifies the remaining hyperparameters \HL{for the method described in} Sec.~\ref{sec:method} that are not given in Sec.~\ref{sec:exp}.

\HL{The class-aware min-filter (Sec.~\ref{sec:proj}) uses a neighborhood scale of $\kappa{=}1.0$, a maximum kernel size of $k_{\max}{=}51$ pixels, and absolute and relative depth margins of $m_{\mathrm{abs}}{=}0.1$\,m and $m_{\mathrm{rel}}{=}0.01$.
Per-point majority fusion (Sec.~\ref{sec:estep}) uses a minimum confidence of $\tau{=}0.2$ and a minimum observation count of $o_{\min}{=}1$.
Mask-prompt region voting uses a minimum of $\rho{=}50$ projected points per region and an agreement threshold of $\alpha{=}0.6$, and excludes only the ADE20K \emph{sky} category from 3D overwriting.}

\emph{Image selection.}
For each ScanNet scene, $200$ RGB frames are sampled uniformly from the frames whose camera poses are valid (i.e., finite) in the original sequence.
The frames are downscaled to $640\times478$ pixels to reduce GPU memory consumption during adaptation, and the intrinsics are scaled by the same factor.
The self-collected captures are used at their native resolution of $640\times512$, with $1{,}113$ RGB images for the Office scene and $871$ for the Flight arena scene.

\begin{table}[H]
  \centering
  \small
  \setlength{\tabcolsep}{6pt}
  \begin{tabular}{lcccc}
    \toprule
    Method & APE (px) $\downarrow$ & PCDP@0.05 (\%) $\uparrow$
           & PCDP@0.10 (\%) $\uparrow$ & 2D mIoU (\%) $\uparrow$ \\
    \midrule
    Original DINOv3 + M2F        & 222.64          & \textbf{33.40} & 46.08          & 61.91 \\
    \method\ without min-filter  & 201.56          & 31.56          & 46.01          & 62.10 \\
    \method\ with min-filter     & \textbf{197.91} & 31.83          & \textbf{46.39} & \textbf{64.31} \\
    \bottomrule
  \end{tabular}
  \caption{Ablation of occlusion filtering on the 50 evaluated ScanNet scenes.
\method is compared with its variant without the class-aware min-filter, with all other settings kept identical.
Results are arithmetic means of per-scene metrics.
Best results are in bold.}
  \label{tab:mf-ablation}
\end{table}

\paragraph{Ablation on occlusion filtering.}
Table~\ref{tab:mf-ablation} isolates the contribution of the class-aware min-filter by comparing \method with a variant in which the filter is disabled and all other settings are kept unchanged.
\method with the min-filter outperforms the variant without it on all metrics, and the gap is most pronounced in segmentation accuracy: without occlusion filtering, adaptation yields only a marginal improvement over the original model.
This suggests that occluded correspondences inject erroneous votes into the 3D consensus.
These errors \HL{can then be} spread over entire image regions by mask-prompt region voting and reinforced \HL{through pseudo-label supervision} in subsequent EM rounds.

Notably, the unfiltered variant still reduces APE, indicating
that even noisy multi-view consensus encourages cross-view consistent
features,
while occlusion filtering is essential for converting this consensus into
accurate semantic supervision.

\section{Visualized Mask-Prompt Region-Voting Pipeline}
\label{app:mask-prompt}

Fig.~\ref{fig:app-mask-prompt} visualizes the mask-prompt region voting \HL{described in} Sec.~\ref{sec:estep}, from point-cloud labels to the final dense pseudo-label map.

\begin{figure}[H]
  \centering
  \includegraphics[width=0.9\linewidth]{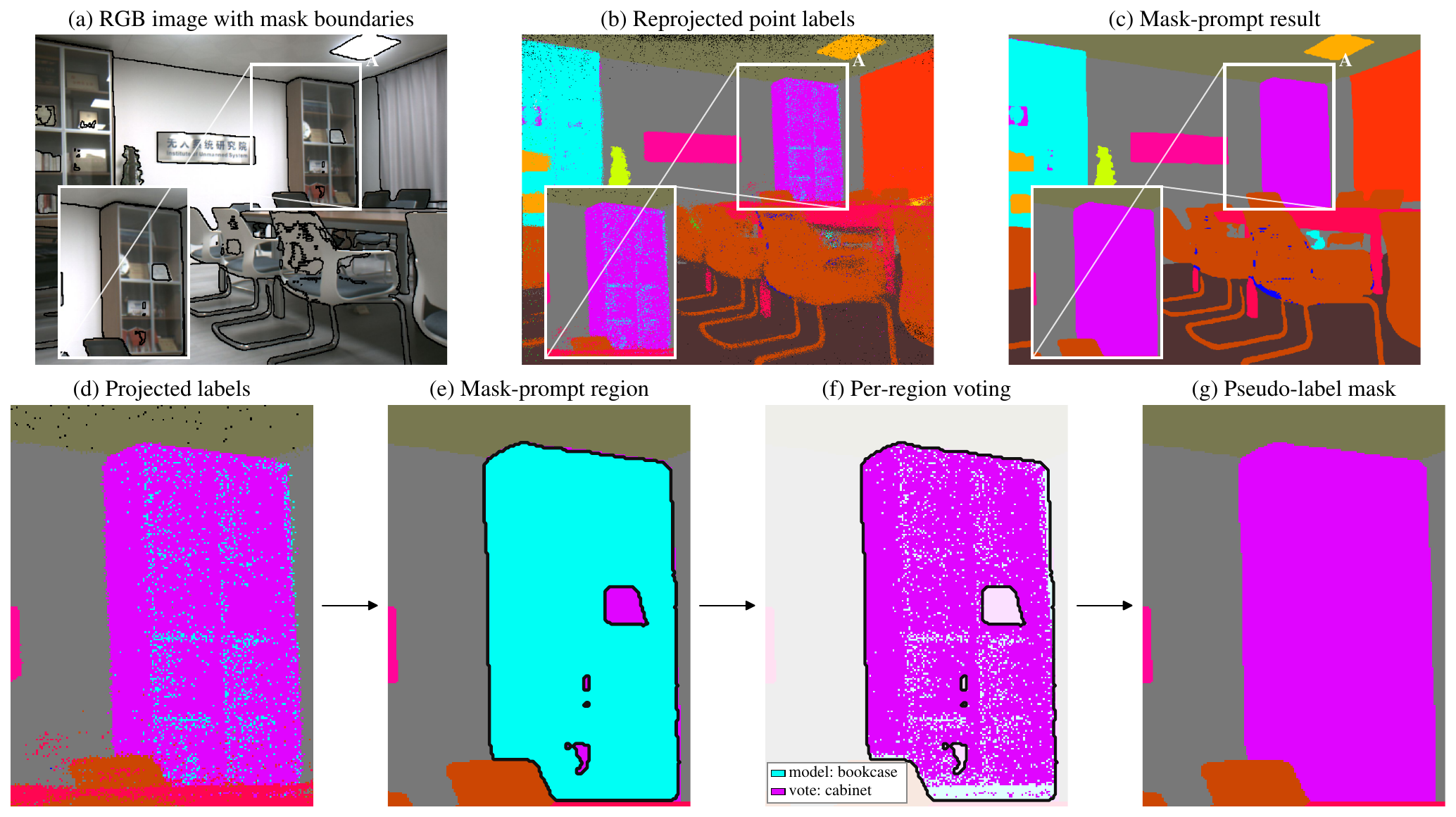}
  \caption{Visualization of mask-prompt region voting. The top row shows
  the RGB image, reprojected 3D point labels, and the dense
  pseudo-label map. The bottom row details the local voting process.}
  \label{fig:app-mask-prompt}
\end{figure}

\section{Detailed Definitions of APE and PCDP}
\label{app:metrics}

The alignment of backbone features before and after scene adaptation is measured using the Average Projection Error (APE) and Percentage of Correctly Dense-matched Points (PCDP) \HL{metrics, following the protocol of} \citet{you2025multiview}.
The registered point cloud and camera poses provide geometric correspondences between views, allowing feature consistency to be evaluated without semantic labels.

\paragraph{Geometry-based reference correspondences.}
For a pair of views $(i,j)$ sharing visible points, a 3D point $\vect{p}_n$ projects to $(x_i,y_i)$ and $(x_j,y_j)$, providing a geometry-based reference correspondence.
The backbone descriptor sampled at $(x_i,y_i)$ is densely matched against the feature grid of view $j$ by cosine similarity, and the argmax location is taken as the predicted match $(\hat{x}_j,\hat{y}_j)$.
The correspondence error is \begin{equation} e_n=\lVert(\hat{x}_j,\hat{y}_j)-(x_j,y_j)\rVert_2, \label{eq:appendix-projection-error} \end{equation} with both locations expressed in \HL{the $\textrm{img\_size}$ coordinate frame}.
Let $M$ denote the number of valid correspondences included in the evaluation.

\paragraph{Average Projection Error.}
APE is the mean pixel distance between a feature match and its geometry-based reference location: \begin{equation} \textrm{APE}=\frac{1}{M}\sum_{n=1}^{M}e_n. \label{eq:appendix-ape} \end{equation}
Lower APE means that feature matches are spatially closer to the correspondences given by the scene geometry.

\paragraph{Percentage of Correctly Dense-matched Points.}
PCDP measures the fraction of valid correspondences whose error is below a threshold proportional to the evaluation image size: \begin{equation} \textrm{PCDP@}\alpha=\frac{1}{M}\sum_{n=1}^{M}\mathbf{1}\!\left[e_n<\alpha\cdot\textrm{img\_size}\right]. \label{eq:appendix-pcdp} \end{equation}
Here, $\mathbf{1}[\cdot]$ is the indicator function and $\alpha$ is the normalized matching tolerance.
The formula gives a fraction, \HL{which is multiplied by} $100$ \HL{when reported as a percentage}.
Results are reported for thresholds $\alpha{=}0.05$ and $0.10$.
Higher PCDP means that a larger fraction of matches meets the specified tolerance.

\section{Additional Qualitative Segmentation Results on ScanNet}
\label{app:scannet-qualitative}

As a complement to the qualitative results in Fig.~\ref{fig:qual-scannet}, Fig.~\ref{fig:qual-scannet-additional} presents additional ScanNet examples before and after \method adaptation, and Fig.~\ref{fig:qual-scannet-cushion} provides \HL{an} example of cross-view segmentation consistency.

\begin{figure}[H]
  \centering
  \includegraphics[width=1.0\linewidth]{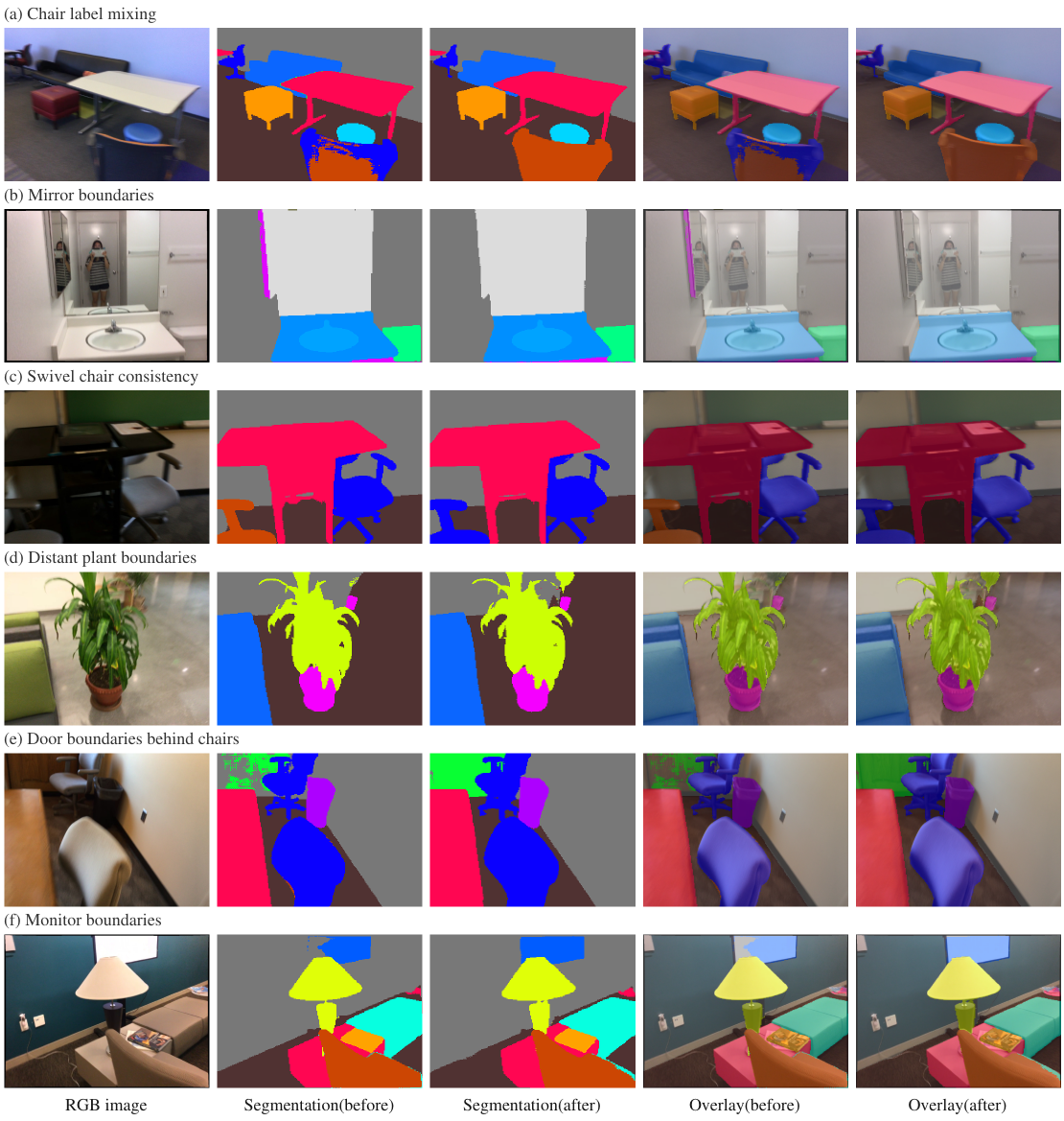}
  \caption{Additional qualitative ScanNet results before and after \method adaptation.
  (a) \HL{Mixed} chair labels are \HL{corrected}.
  \HL{Brown} denotes \emph{chair}, and dark blue denotes \emph{swivel chair}.
  (b) The \emph{mirror} boundary region previously mislabeled as \emph{cabinet} is corrected.
  (c) \HL{Chair predictions become consistent with the more appropriate
  \emph{swivel chair} category.}
  (d) The boundary of a distant, visually blurred \emph{plant} is better delineated.
  (e) The \emph{door} boundary behind the chairs is segmented more accurately.
  (f) Predictions along the \emph{monitor} boundary are corrected.
  Colors denote semantic classes, with the same palette used before and after adaptation.}
  \label{fig:qual-scannet-additional}
\end{figure}

\begin{figure}[H]
  \centering
  \includegraphics[width=1.0\linewidth]{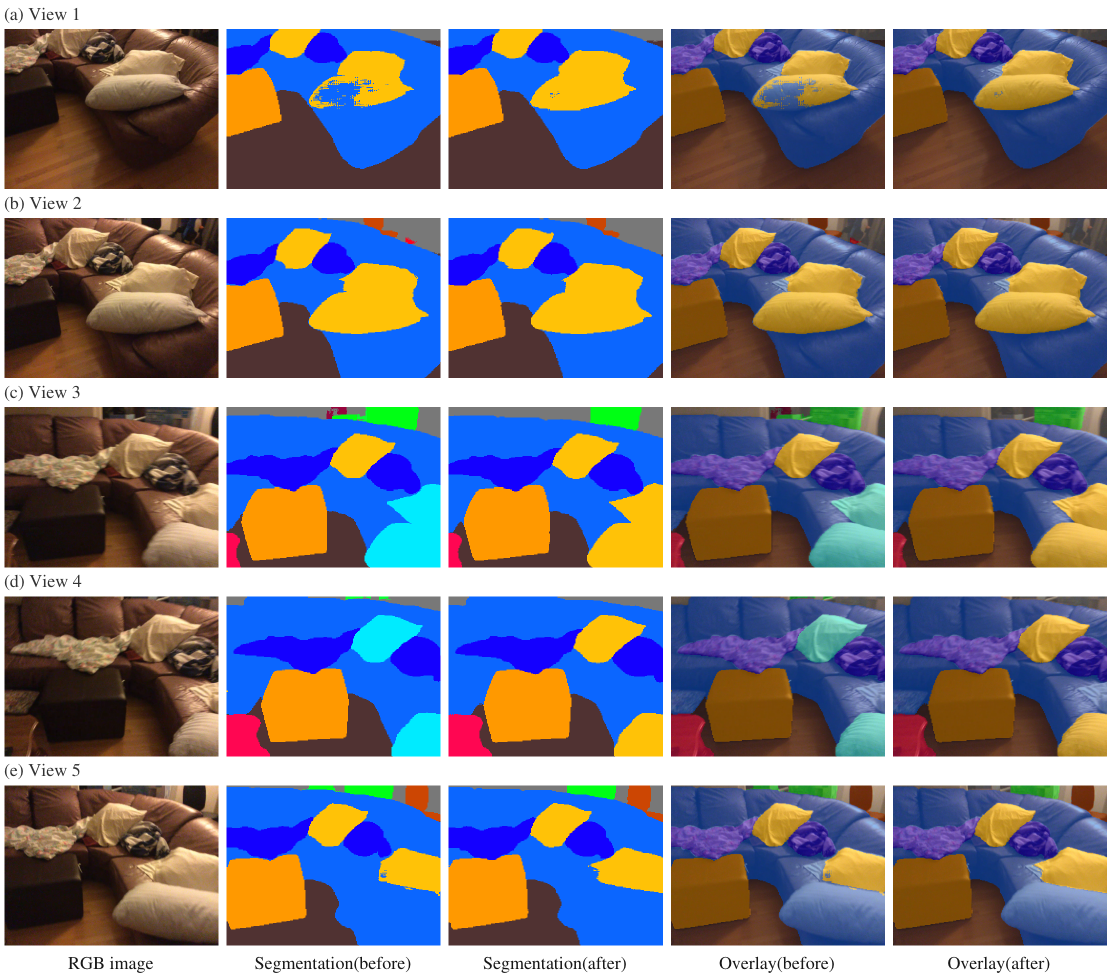}
 \caption{Qualitative results showing improved segmentation consistency \HL{after adaptation with} \method\ on ScanNet.
  Multi-view consistency fine-tuning yields a more accurate boundary for the \emph{cushion} (yellow) in view (a).
  In views (c) and (d), \HL{regions} previously labeled as \emph{pillow} (light blue) are \HL{relabeled as} \emph{cushion}, agreeing with the predictions in the other views.}
  \label{fig:qual-scannet-cushion}
\end{figure}

\section{Additional Qualitative Segmentation Results on Self-Collected Data}
\label{app:self-collected-qualitative}

As a complement to the deployment results in Sec.~\ref{sec:qual-deploy},
Fig.~\ref{fig:qual-indoor} and Fig.~\ref{fig:qual-uav} present qualitative
results before and after \method adaptation on the office and flight arena
captures, respectively.

\begin{figure}[H]
  \centering
  \includegraphics[width=0.97\linewidth]{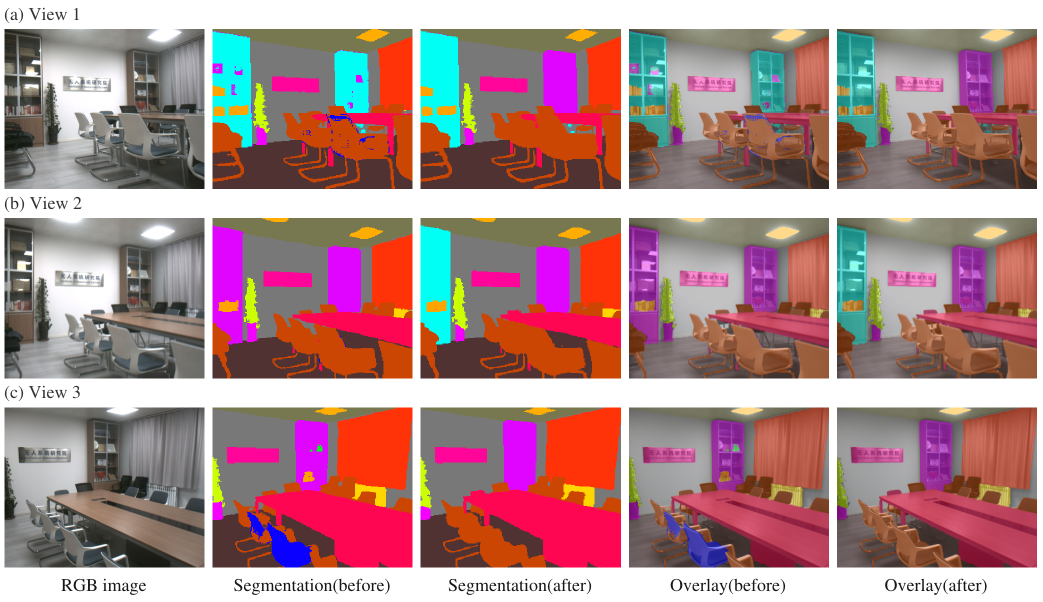}
 \caption{Qualitative Office results before and after \method adaptation.
  In views (a) and (c), regions predicted as \emph{swivel chair} (dark blue) are \HL{relabeled as} \emph{chair} (brown), resolving the mixture of related categories within a single object.
  Across views (a)--(c), the left and right bookshelves are consistently labeled as \emph{bookcase} (light blue) and \emph{cabinet} (purple), respectively, after adaptation.}
  \label{fig:qual-indoor}
  \vspace{8pt}
  \includegraphics[width=0.97\linewidth]{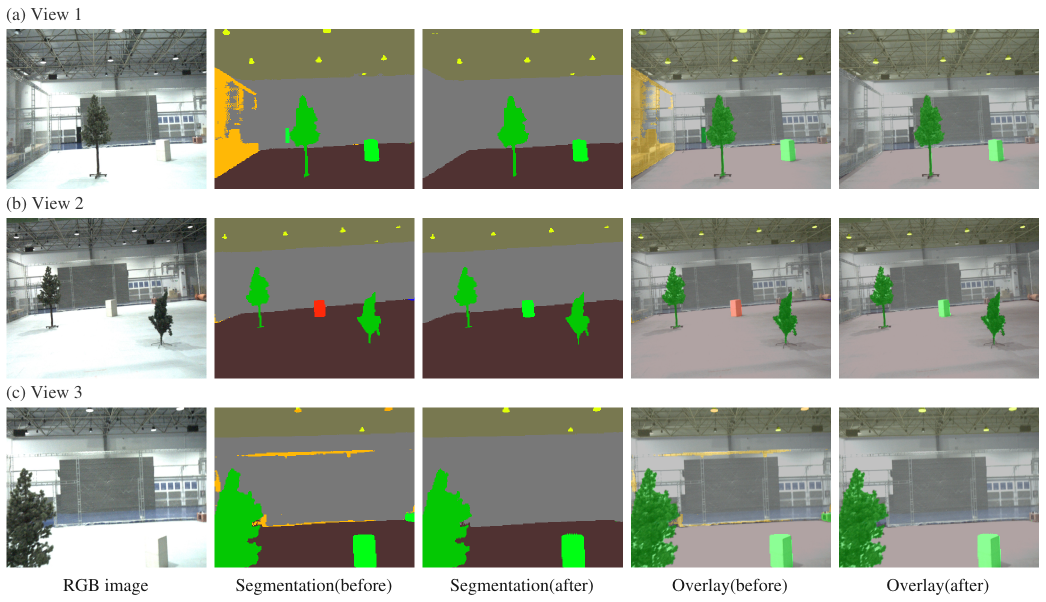}
  \caption{Qualitative Flight arena results before and after \method adaptation.
  In view (b), the region predicted as \emph{rock} (red) is \HL{relabeled as} \emph{box} (bright green), agreeing with views (a) and (c).
  In view (c), the two regions at the top of the image predicted as \emph{light} (orange-yellow) are \HL{relabeled as} \emph{lamp} (light yellow), consistent with the remaining lamp region in the same view and with views (a) and (b).}
  \label{fig:qual-uav}
\end{figure}

\endgroup

\end{document}